\documentclass[10pt,twocolumn,letterpaper]{article}

\usepackage[T1]{fontenc}
\usepackage{times}
\usepackage[letterpaper,left=0.8in,right=0.8in,top=0.85in,bottom=0.9in]{geometry}
\usepackage{graphicx}
\usepackage{amsmath,amssymb}
\usepackage[dvipsnames]{xcolor}
\usepackage{booktabs,multirow}
\usepackage[numbers,sort&compress]{natbib}
\usepackage[font=small,labelfont=bf,labelsep=period]{caption}
\usepackage[font=footnotesize]{subcaption}
\usepackage[hyphens]{url}
\usepackage{microtype}
\usepackage{flushend}
\makeatletter
\renewcommand\section{\@startsection{section}{1}{\z@}%
    {-3.5ex\@plus -1ex \@minus -.2ex}%
    {2.3ex\@plus .2ex}%
    {\normalfont\large\bfseries\raggedright}}
\renewcommand\subsection{\@startsection{subsection}{2}{\z@}%
    {-3.25ex\@plus -1ex \@minus -.2ex}%
    {1.5ex\@plus .2ex}%
    {\normalfont\fontsize{10.5}{12.5}\selectfont\bfseries\raggedright}}
\makeatother

\newcommand{\cividelta}[1]{\,{\scriptsize\textcolor{RoyalBlue}{$(#1)$}}}
\newcommand{\cividrop}[1]{\,{\scriptsize$(#1)$}}

\usepackage[hidelinks,breaklinks]{hyperref}
\hypersetup{
    pdftitle={Contact-Informed Visuomotor Interface: Learning Force-Vision Fusion in Image Space for Contact-Rich Manipulation},
    pdfsubject={Contact-informed visual interfaces for robotic manipulation},
    pdfkeywords={robotic manipulation, force sensing, response distillation, visuomotor policy}
}

\title{Contact-Informed Visuomotor Interface: Learning Force--Vision Fusion in Image Space for Contact-Rich Manipulation}

\newif\ifCIVIHTML
\makeatletter
\ifcsname iflatexml\endcsname
    \CIVIHTMLtrue
\else
    \CIVIHTMLfalse
\fi
\makeatother

\ifCIVIHTML
\usepackage{authblk}

\author[1]{Chenxi Liu\textsuperscript{*}}
\author[2]{Haorun Jia\textsuperscript{*}}
\author[2]{Guoshai Yang}
\author[2]{Feng Wang\textsuperscript{\textdagger}}
\author[1]{Chenyu Liu\textsuperscript{\textdagger}}
\affil[1]{Northwestern Polytechnical University}
\affil[2]{China University of Geosciences, Wuhan, China}

\newcommand{\civiauthornotes}{%
    {\footnotesize
    \textsuperscript{*}Equal contribution.\par
    \textsuperscript{\textdagger}Corresponding authors:
    Chenyu Liu (\texttt{chenyuliu@nwpu.edu.cn});
    Feng Wang (\texttt{wangfeng@cug.edu.cn}).\par}%
}
\else
\author{%
    Chenxi Liu$^{1,*}$ \quad
    Haorun Jia$^{2,*}$ \quad
    Guoshai Yang$^{2}$ \quad
    Feng Wang$^{2,\dagger}$ \quad
    Chenyu Liu$^{1,\dagger}$ \\[3pt]
    {\small $^{1}$Northwestern Polytechnical University \quad
    $^{2}$China University of Geosciences, Wuhan, China} \\[2pt]
    {\footnotesize $^{*}$Equal contribution.} \\
    {\footnotesize $^{\dagger}$Corresponding authors:
    Chenyu Liu (\texttt{chenyuliu@nwpu.edu.cn});
    Feng Wang (\texttt{wangfeng@cug.edu.cn}).}%
}
\newcommand{\civiauthornotes}{}
\fi

\hypersetup{pdfauthor={Chenxi Liu, Haorun Jia, Guoshai Yang, Feng Wang, Chenyu Liu}}

\date{}

\begin{document}
\makeatletter
\newcommand{\introfigure}{%
    \includegraphics[width=\textwidth]{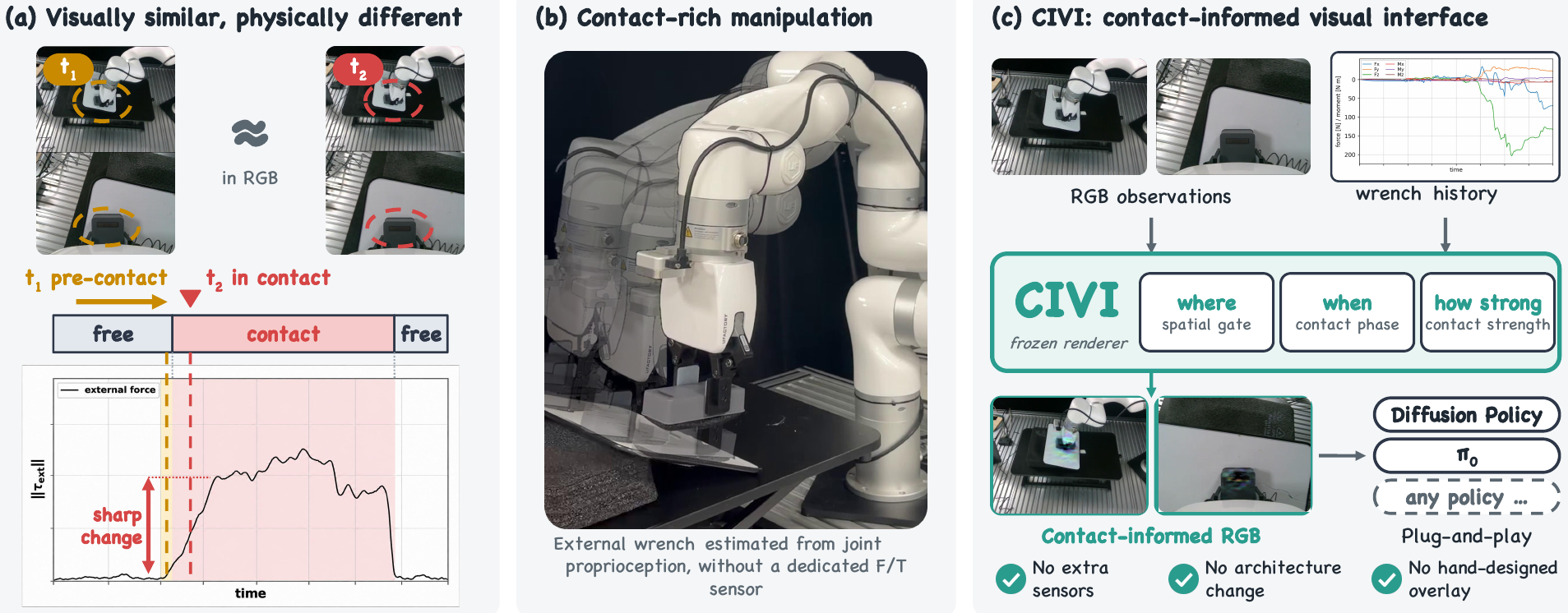}%
}
\newcommand{\teasercaption}{%
    \textbf{Overview of CIVI.}
    (a)~Visually similar observations can correspond to different contact states: the frames just before contact ($t_1$) and just after contact ($t_2$) look nearly identical in RGB, while the estimated external wrench changes sharply at the transition from free motion to contact. (b)~External joint torques are estimated from the joint-torque sensing built into a commodity arm. (c)~CIVI is a frozen renderer that encodes the wrench history into the RGB observations, predicting \emph{where}, \emph{when}, and \emph{how strongly} the image should be modified. Any visuomotor policy can consume the resulting contact-informed images without~any~changes~to~its~architecture.%
}
\ifCIVIHTML
% LaTeXML (arXiv HTML preview): canonical top-level \maketitle with the
% authblk author/affiliation associations, outside \twocolumn so the
% title block is rendered once before the teaser figure.
\maketitle
{\centering\civiauthornotes}
\begin{figure*}[t]
    \centering
    \introfigure
    \caption{\teasercaption}
    \label{fig:teaser}
\end{figure*}
\else
% TeX path keeps the original compact preprint title block.
\renewcommand{\@maketitle}{%
    \begingroup
    \centering
    {\LARGE \@title\par}%
    \vspace{0.55em}%
    {\large \lineskip .3em
        \begin{tabular}[t]{c}\@author\end{tabular}\par}%
    \endgroup
    \vspace{0.35em}%
}
\twocolumn[{%
    \@maketitle
    {\centering\civiauthornotes}
    \begin{center}
        \introfigure
        \captionof{figure}{\teasercaption}
        \label{fig:teaser}
    \end{center}
}]
\fi
\makeatother

\begin{abstract}
Visually similar observations can correspond to different
contact states and interaction loads in contact-rich manipulation.
We present CIVI, a Contact-Informed Visuomotor Interface
that learns to encode force and torque information into
RGB observations for reuse across visuomotor policies.
An action-supervised teacher fuses wrench histories with
visual tokens to learn contact-sensitive representations.
A student renderer distills these representations into image
residuals by matching the teacher's feature responses to
paired wrench histories, with images and contact switches
held fixed.
The rendered images are supervised through a frozen visual
pathway using response alignment and an auxiliary
absolute-context loss.
Contact gating activates rendering during interaction.
Within each task, the frozen renderer is shared across
downstream policies trained or fine-tuned with their original
architectures and action-learning objectives.
Experiments on LIBERO-FT, ForceBench, and three real-world
tasks evaluate CIVI across visual backbones and policy families.
On Weight Sort, CIVI increases $\pi_0$ success from 44.5\%
to 79.0\%.
On the real-world tasks, CIVI improves average success by
20.0 percentage points for $\pi_0$ and 18.3 percentage points
for Diffusion Policy.
\end{abstract}

\section{Introduction}
\label{sec:intro}

Contact-rich manipulation requires policies to distinguish
physical interaction states that can appear nearly identical
in RGB observations.
A tool approaching a surface and one pressing against it
may look similar, while requiring different actions.
Maintaining contact and adjusting interaction loads
therefore depend on feedback beyond visual appearance.
Force and torque signals provide this feedback.
The central problem is how to represent such information
in a form that visuomotor policies can use to guide
their actions.

Existing approaches incorporate physical interaction
signals through two main routes.
One integrates force, torque, or tactile information
into policy representations through cross-modal fusion,
feature modulation, or distillation into tokens predicted
from visual observations and robot states
~\cite{he2024foar,yu2025forcevla,zhang2025tavla,morissette2026tactile,zhao2026fdvla,gubernatorov2026hapticvla}.
The other uses predefined visual encodings to embed tactile
or contact measurements into camera images
~\cite{van2026tapvla,dogan2026visible}.
The first route learns interaction representations within
a policy architecture; the second delivers interaction
information through the image interface.

External joint torques motivate a learned image-space
representation.
Estimated from proprioception, these signals describe
arm--environment interaction in joint space.
Expressing them in an image requires determining where
they should affect visual observations and how they should
be encoded to support action prediction.
Both decisions depend on the scene and the manipulation
task.
\looseness=-1 Learning this mapping under action supervision offers
a way to connect torque information with task-relevant
visual representations.
RGB observations then provide a common interface through
which different policies can access the learned encoding. An action-supervised teacher can learn how torque histories should influence visual features.
Distilling this fusion into image residuals makes the learned encoding accessible through each policy's existing visual pathway.
Once trained, the renderer can be frozen and reused across policies while preserving their original architectures and action-learning objectives.

We propose CIVI, a Contact-Informed Visuomotor Interface
that learns this torque-to-image mapping through
teacher--student distillation.
First, a teacher diffusion policy integrates external
joint-torque histories estimated by NEXT
~\cite{oh2026factr2} into visual tokens through
cross-attention, using image tokens as queries.
Action supervision trains the teacher to form
torque-conditioned visual representations for action
prediction.
The fusion-induced representation changes provide supervision
for the student.
Second, a student renderer predicts an RGB residual
that determines the location and
magnitude of image modifications.
The rendered images pass through the teacher's frozen
visual encoding pathway, and their tokens are aligned
with the teacher's fused context.
This alignment teaches the renderer to express the
teacher's visual--torque representations in image space.

For each task, we train one CIVI renderer and freeze it
for reuse across downstream policies.
Each policy is trained or fine-tuned on CIVI-rendered
observations using its own visual encoder, architecture,
and action-learning objective.
This separates learning the torque-to-image mapping
from training the downstream policy.
Experiments on three real-world contact-rich tasks
using two robot arms show that CIVI improves average
success by 18.3 percentage points for Diffusion Policy
and 20.0 percentage points for $\pi_0$.

Our contributions are threefold:
\begin{itemize}

\item \textbf{Action-Supervised Visual--Torque Fusion.}
\looseness=-1 We develop a teacher policy that learns torque-conditioned
visual representations under action supervision.
A phase-aware image token-masking curriculum encourages
the use of torque information during interaction and keeps
visual tokens unmasked in free-space motion.

\item \textbf{Teacher-Guided Image-Space Distillation.}
We use the teacher's fusion-induced representation changes
to train an RGB renderer
through token alignment with a frozen visual encoding
pathway.
The resulting full-image residuals encode the
teacher's fused context into RGB observations.

\item \textbf{A Reusable Contact-Informed Visual Interface.}
\looseness=-1 We combine online external-torque estimation,
contact-phase prediction, and a frozen renderer into
a shared RGB interface.
Within each task, the same renderer supports training
or fine-tuning different visuomotor policies while
retaining their architectures and action-learning
objectives.

\end{itemize}

\section{Related Work}
\label{sec:related_work}

\begin{figure*}[t]
    \centering
    \includegraphics[width=\textwidth]{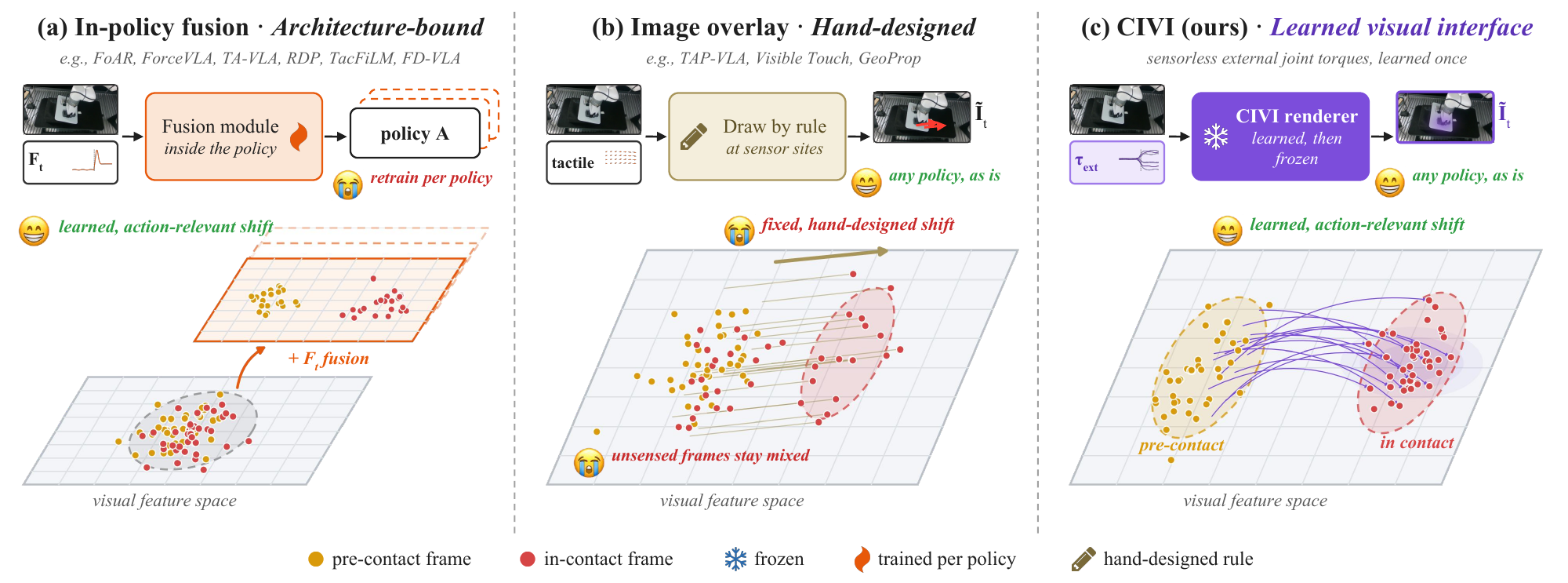}
    \caption{\textbf{How physical signals reach a visuomotor policy.} (a)~In-policy fusion separates them only inside the latent space of the policy it was trained with, so the fusion must be redesigned and retrained for every new policy~\cite{he2024foar,yu2025forcevla,zhang2025tavla,xue2025rdp,morissette2026tactile,zhao2026fdvla}. (b)~Image overlays draw sensor readings onto the image with hand-designed rules. They require sensors at known image locations and apply a fixed shift, so frames without a sensed contact remain mixed~\cite{van2026tapvla,dogan2026visible,zhao2026geoprop}. (c)~CIVI learns from sensorless external joint torques how the image should be modified. This yields an action-relevant separation in the visual feature space that any policy can use unchanged. Feature-space plots are schematic.}
    \label{fig:related}
\end{figure*}

\paragraph{Contact-rich manipulation and contact sensing.} Contact-rich manipulation involves contact establishment, friction, sliding, collision, and varying interaction forces. Compared with free-space motion, slight pose errors can cause sharp force canges, insertion failures, or damage to the manipulated objects, so purely vision-based geometric reasoning is often insufficient~\cite{suomalainen2022contact,tsuji2025contact}. Classical approaches regulate contact with impedance, admittance, or hybrid force-position control combined with dynamic models and high-frequency force feedback. They provide interpretable and stable contact behavior but typically require accurate models, task-specific controllers, or dedicated force sensors~\cite{suomalainen2022contact}. Learning-based policies increasingly incorporate force, torque, and tactile signals~\cite{xie2025forceful}, yet wrist external force sensors and tactile skins add cost and fragility to the hardware. Recent work shows that contact information can instead be recovered from the proprioception of commodity arms: FACTR~2 learns to estimate external joint torques from free-motion data~\cite{oh2026factr2}, and CoPRE detects contact by comparing expected and measured joint torques~\cite{zhu2026copre}. CIVI builds on such sensorless estimates methods and uses external joint torques as its contact information signal.

\paragraph{Contact signals inside visuomotor policies.} \looseness=-1 A common way to use physical signals is to fuse them into the policy network(Fig.~\ref{fig:related}a). FoAR fuses force/torque features with visual features under the guidance of a contact predictor~\cite{he2024foar}, ForceVLA routes vision-language embeddings and force readings through a force-aware mixture-of-experts module during action decoding~\cite{yu2025forcevla}, and TA-VLA studies where torque should enter a VLA, finding decoder-side adapters more effective than encoder-side ones~\cite{zhang2025tavla}. Reactive Diffusion Policy adds a fast tactile/force feedback branch to a slow diffusion policy~\cite{xue2025rdp}, and TacFiLM modulates visual features with tactile representations~\cite{morissette2026tactile}. Other methods forecast future tactile or force states to guide action generation~\cite{zang2026tacforesight,tao2026foretac,he2026fawam}, or distill force or tactile knowledge into tokens predicted from vision and robot state so that the sensor is not needed at inference~\cite{zhao2026fdvla,gubernatorov2026hapticvla}. All of these designs place the physical signal in policy-specific tokens, adapters, or branches. The resulting contact representation is tied to the architecture it was trained in, so each new policy requires redesigning and retraining the fusion. In contrast, CIVI learns the contact representation once and delivers it through the policy's existing visual input.

\paragraph{Contact information in image space.} Another line of work makes non-visual information visible to image-conditioned policies(Fig.~\ref{fig:related}b). TAP-VLA draws shear-force maps from visuo-tactile sensors as arrows on the camera images~\cite{van2026tapvla}, and Visible Touch projects the readings of fingertip contact sensors into the image through forward kinematics and overlays them as colored arrows~\cite{dogan2026visible}. GeoProp grounds robot state in the image by projecting it onto the camera view and sampling the corresponding visual features~\cite{zhao2026geoprop}. These methods show that the visual pathway can carry physical information, but they rely on signals attached to known locations and on hand-designed rules for where and how to draw them. External joint torques describe the interaction of the whole arm and have no direct correspondence on the image plane, so no such rule is available. CIVI instead learns this mapping: a teacher policy trained with action supervision identifies which torque information matters and where it should act, and a renderer distills this effect into contact-enhanced images that different visuomotor policies can consume through their existing visual inputs(Fig.~\ref{fig:related}c).

\section{Method}
\label{sec:method}

\begin{figure*}[t]
    \centering
    % Original Feishu layout and xArm imagery; local vector typography and notation aligned with this section.
    \includegraphics[width=\textwidth]{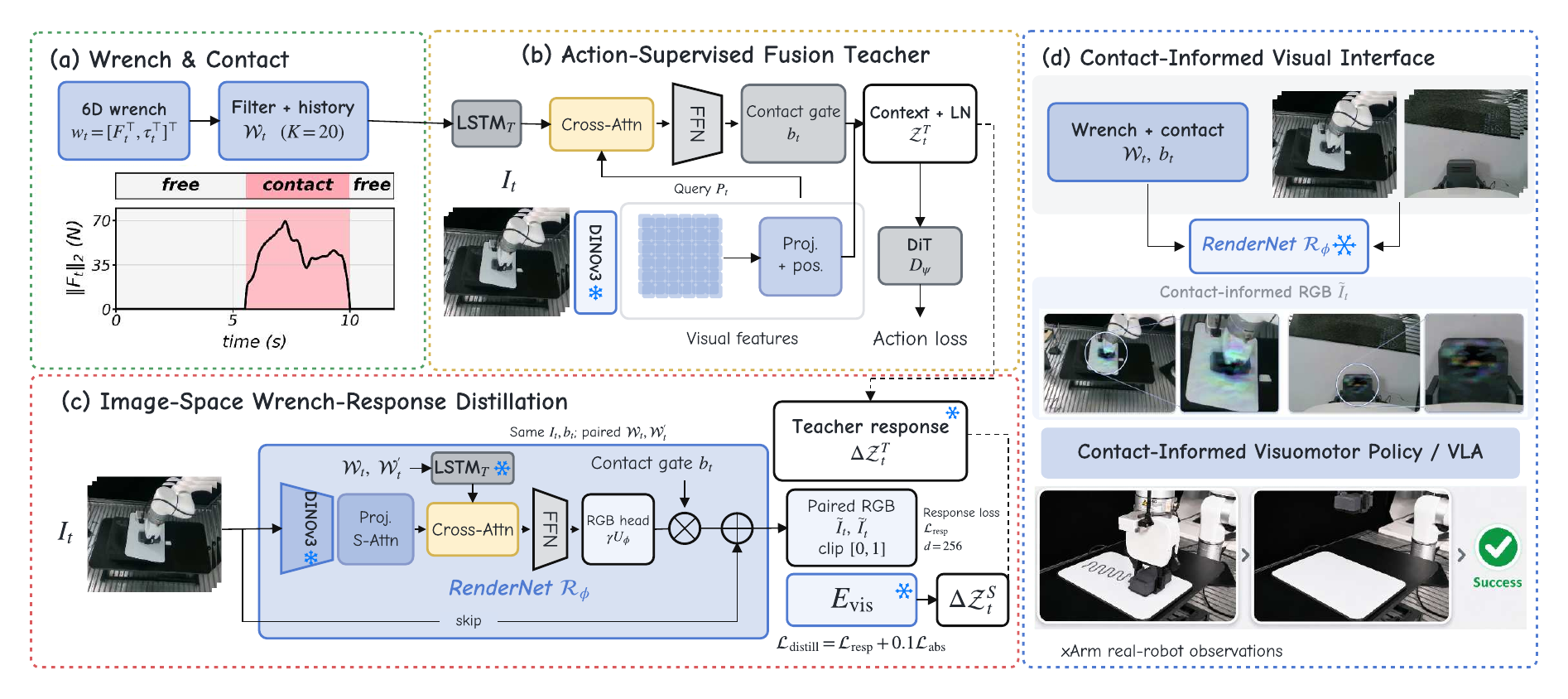}
    \caption{\textbf{Overview of Method.}
    (a) Causal filtering constructs a signed wrench history and a binary contact switch. (b) An action-supervised teacher fuses this history into frozen DINOv3 visual tokens through gated residual cross-attention and conditions a diffusion transformer. (c) With images and contact switches held fixed, a student renderer reproduces the teacher's feature response to replacing the wrench history. The rendered images are re-encoded by the frozen visual pathway, with supervision in the full context space and an auxiliary absolute-context loss. (d) At deployment, the frozen renderer converts camera images and online wrench measurements into contact-informed RGB observations for downstream visuomotor policies.}
    \label{fig:method}
\end{figure*}

We propose CIVI, a Contact-Informed Visuomotor Interface that encodes end-effector wrench information into RGB observations. As illustrated in Fig.~\ref{fig:method}, CIVI is learned through teacher--student distillation. An action-supervised teacher first integrates wrench histories into visual tokens. A student renderer then learns to reproduce the teacher's response to these signals through image modifications, using the teacher's frozen visual encoding pathway. After distillation, the renderer is frozen and combined with causal contact detection to provide contact-informed observations for downstream visuomotor~policies~at~deployment.

\subsection{Action-Supervised Vision--Wrench Fusion}
\label{sec:teacher}

Let $w_t=[F_t^\top,\tau_t^\top]^\top\in\mathbb{R}^{6}$ denote the end-effector wrench and $\mathcal{W}_t$ its most recent $K=20$ filtered and normalized measurements. A causal binary switch $b_t$ indicates contact based on the force magnitude with temporal persistence.

The teacher learns visual--wrench representations through demonstrated actions. For clarity, we describe fusion for one image and omit camera and observation indices. A frozen DINOv3 backbone~\cite{simeoni2025dinov3}, followed by a trainable projection and positional and camera embeddings, produces visual tokens $P_t$. An LSTM encodes the wrench history into temporal features $H_t^w$. Two residual cross-attention blocks use visual tokens as queries and wrench features as keys and values, with each block including a subsequent feed-forward network. Denoting the complete fusion module by $\mathcal{F}$, the teacher context is
\begin{equation}
\begin{aligned}
H_t^w
&=\operatorname{LSTM}_{T}(\mathcal{W}_t),\\
Z_t^T
&=\operatorname{LN}\left(
P_t+b_t\left[\mathcal{F}(P_t,H_t^w)-P_t\right]
\right).
\end{aligned}
\label{eq:teacher_fusion}
\end{equation}
This formulation bypasses the entire fusion module during free motion and enables it during contact.

Tokens from all camera views and observation steps are concatenated into the policy context $\mathcal{Z}_t^T$, which conditions a diffusion transformer. Our implementation uses two camera views and two observation steps. Given a demonstrated action sequence $A_t$, we construct a noisy action sequence at diffusion step $n$ as
\begin{equation}
A_t^{(n)}
=\sqrt{\bar{\alpha}_n}A_t
+\sqrt{1-\bar{\alpha}_n}\,\epsilon,
\qquad\epsilon\sim\mathcal{N}(0,I),
\label{eq:action_diffusion}
\end{equation}
where $\bar{\alpha}_n$ is determined by the diffusion noise schedule. With the standard diffusion noise-prediction objective~\cite{chi2023diffusion}, the teacher is trained as follows:
\begin{equation}
\mathcal{L}_{\mathrm{teacher}}
=\mathbb{E}_{\mathcal{D},n,\epsilon}
\left[\left\|
D_\psi(A_t^{(n)},n,\mathcal{Z}_t^T)-\epsilon
\right\|_2^2\right],
\label{eq:teacher_objective}
\end{equation}
where $\mathcal{D}$ denotes the demonstration dataset. The visual projection, wrench encoder, fusion blocks, and diffusion transformer are optimized jointly, while the DINOv3 backbone remains frozen. Visual tokens remain available throughout training. After action-supervised training, we freeze the complete teacher to construct the distillation targets.

\subsection{Image-Space Distillation of Wrench Responses}
\label{sec:distillation}

The student transfers the teacher's response to wrench inputs into RGB observations. Its residual branch $U_\phi$ projects frozen DINOv3 features into image tokens, applies image self-attention and visual--wrench cross-attention, and decodes a $16\times16$ RGB residual for each patch. A frozen copy of the teacher's wrench encoder supplies the temporal features. The patch residuals are assembled into a full-resolution image; the image projection, attention layers, and residual decoder are learned during distillation.

\paragraph{Contact-gated rendering.}
For an image $I_t\in[0,1]\allowbreak^{H\times W\times3}$, the rendered observation is
\begin{equation}
\begin{aligned}
\widetilde{I}_t
&=\mathcal{R}_\phi(I_t,\mathcal{W}_t,b_t)\\
&=\operatorname{clip}_{[0,1]}\left(
I_t+\gamma b_t U_\phi(I_t,\mathcal{W}_t)
\right),
\end{aligned}
\label{eq:residual_rendering}
\end{equation}
where $\gamma=0.08$ scales the linear residual without bounding its amplitude. The contact switch determines when rendering is active, and the original image is recovered exactly when $b_t=0$. During contact, modifications may span the full image; the output is constrained only to the~valid~RGB~color~range.

\paragraph{Response supervision from teacher fusion.}
For each training window, we pair its observed history $\mathcal{W}_t$ with an alternative history $\mathcal{W}'_t$ from a different episode. The alternative is sampled within the same training or validation partition and matches the contact-switch pattern across observation steps. Images and switches remain identical for the two histories, so their context difference measures the teacher's response to the wrench input while holding visual input fixed.

We supervise rendering through the teacher's frozen visual encoding pathway $E_{\mathrm{vis}}$, consisting of the DINOv3 backbone, visual projection, embeddings, and final normalization. For either history $\mathcal{W}$, the student context is
\begin{equation}
Z_t^S(\mathcal{W})
=E_{\mathrm{vis}}\left(\mathcal{R}_\phi(I_t,\mathcal{W},b_t)\right).
\label{eq:student_context}
\end{equation}
Let $Z_t^T(\mathcal{W})$ denote the corresponding teacher context from Eq.~\ref{eq:teacher_fusion}. We concatenate contexts across views and observation steps into $\mathcal{Z}_t^T(\mathcal{W})$ and $\mathcal{Z}_t^S(\mathcal{W})$. Their responses to replacing the history are
\begin{equation}
\begin{aligned}
\Delta\mathcal{Z}_t^T
&=\mathcal{Z}_t^T(\mathcal{W}_t)-\mathcal{Z}_t^T(\mathcal{W}'_t),\\
\Delta\mathcal{Z}_t^S
&=\mathcal{Z}_t^S(\mathcal{W}_t)-\mathcal{Z}_t^S(\mathcal{W}'_t).
\end{aligned}
\label{eq:contact_response}
\end{equation}
The target retains the full signed feature difference at each patch, preserving both the direction and magnitude of the teacher's response.
\looseness=-2 An image-only renderer would produce identical contexts for the paired histories and therefore a zero response. Matching the teacher's nonzero response explicitly requires the rendered representation to depend on the wrench input as well.

\paragraph{Full-context response alignment.}
Let $\mathcal{A}$ index context tokens whose contact switch is active and $N_c=|\mathcal{A}|$. We match the responses in the complete $d=256$ dimensional context space as follows:
\begin{equation}
\mathcal{L}_{\mathrm{resp}}
=\frac{1}{N_c d}\left\|
\Delta\mathcal{Z}_{t,\mathcal{A}}^S
-\operatorname{sg}(\Delta\mathcal{Z}_{t,\mathcal{A}}^T)
\right\|_F^2,
\label{eq:response_distillation}
\end{equation}
where $\operatorname{sg}$ denotes stop-gradient. An auxiliary loss anchors the student context under the observed history to the teacher's fused context:
\begin{equation}
\mathcal{L}_{\mathrm{abs}}
=\frac{1}{N_c d}\left\|
\mathcal{Z}_{t,\mathcal{A}}^S(\mathcal{W}_t)
-\operatorname{sg}(\mathcal{Z}_{t,\mathcal{A}}^T(\mathcal{W}_t))
\right\|_F^2.
\label{eq:absolute_distillation}
\end{equation}
The distillation objective is
\begin{equation}
\mathcal{L}_{\mathrm{distill}}
=\mathcal{L}_{\mathrm{resp}}+0.1\mathcal{L}_{\mathrm{abs}}.
\label{eq:distillation_objective}
\end{equation}
Response differences leave components shared by both conditions unconstrained; the auxiliary term anchors these components to the teacher's absolute context under the observed history. Gradients therefore propagate through the frozen visual pathway to the rendered pixels, while the teacher and the copied wrench encoder remain fixed. We select the renderer using held-out response error.

\subsection{Contact-Informed Visual Interface}
\label{sec:civi}

At deployment, incoming wrench measurements pass through the same causal filter, contact detector, and normalization used for training. CIVI produces a contact-informed image from the current image, wrench history, and contact switch:
\begin{equation}
\widetilde{I}_t
=\mathcal{R}_\phi\left(I_t,\mathcal{W}_t,b_t\right).
\label{eq:civi_interface}
\end{equation}
Only the observed history is required online; alternative histories are used solely to construct paired distillation targets. The interface continues to use wrench measurements at inference, while downstream policies receive the resulting RGB observations through their existing visual inputs.

\looseness=-1 After distillation, the renderer remains frozen during downstream policy training and deployment. Downstream policies are trained or fine-tuned on CIVI-rendered observations using their original action-learning objectives. Each policy processes these images with its own visual encoder and combines them with its existing inputs, such as robot states or task instructions. This RGB interface lets the same learned wrench-to-image mapping transfer across policy architectures, so downstream policies simply reuse their existing visual understanding.

\begin{figure*}[t]
    \centering
    \includegraphics[width=\textwidth]{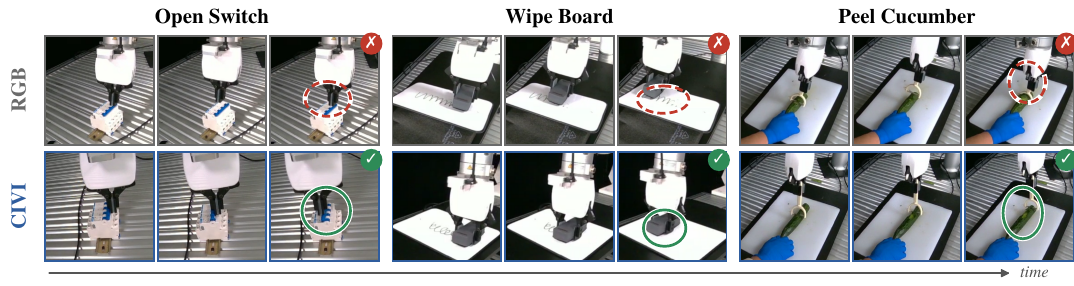}
    \caption{\textbf{Representative real-world rollouts.}
    Each task shows a failed RGB rollout (top) and a successful CIVI rollout (bottom). Frames progress from left to right; circles highlight the task outcomes at the interaction region in the final frames.}
    \label{fig:contact_comparison}
\end{figure*}

\section{Evaluation}
\label{sec:experiments}

We evaluate CIVI on LIBERO-FT, ForceBench, and three real-world contact-rich tasks. The evaluation examines success across visual backbones and policy architectures, the RGB observations supplied by the renderer, and the transfer of teacher responses into the student's visual features.

\subsection{Experimental Setup}
\label{sec:experimental_setup}

\paragraph{Simulation tasks.}
We use K4 and K10 from LIBERO-FT and Weight Sort from ForceBench. K4 requires closing the bottom drawer and opening the top drawer; K10 requires closing a drawer and placing a black bowl. Weight Sort requires sorting objects by weight. Each LIBERO-FT configuration is evaluated on 50 initial states with three policy sampling seeds, giving 150 rollouts. The LIBERO DP experiments use 45 training and five validation demonstrations. Weight Sort uses demonstrations from scenes 0--199, split into 180 training and 20 validation episodes, and is evaluated on 200 scenes indexed 300--499 with policy seed 42.

\paragraph{Policies.}
We compare Diffusion Policy (DP)~\cite{chi2023diffusion} with frozen DINOv3~\cite{simeoni2025dinov3} or ImageNet-pretrained ViT-B/16 visual features, and $\pi_0$~\cite{black2024pi0}, using original RGB observations or CIVI-rendered observations. We also evaluate an ImageNet ViT-B/16 DP with a wrench input (DP-Force) and the contact-aware teacher. For Weight Sort, the RGB $\pi_0$ baseline uses a 27,500-step LoRA checkpoint and CIVI-$\pi_0$ uses a 20,000-step LoRA checkpoint. The LIBERO results use the earlier constrained renderer, while Weight Sort uses the CIVI renderer described in Sec.~\ref{sec:distillation}.

\paragraph{Real-world tasks.}
We use three tasks on an xArm robot: \textit{Wipe Board}, \textit{Peel Cucumber}, and \textit{Open Switch} (Fig.~\ref{fig:contact_comparison}). A trial succeeds if the target markings are fully removed, the cucumber skin is removed over more than $8\,\mathrm{cm}$, or the circuit breaker is fully toggled, respectively. Each task has 45 demonstrations; Wipe Board and Peel Cucumber cover three working heights. The real-world experiments use the earlier CIVI implementation with external joint torques estimated by NEXT~\cite{oh2026factr2}. For $\pi_0$ and DP, we compare policies trained on RGB images and CIVI images, and include TA-VLA~\cite{zhang2025tavla}. Each configuration is evaluated over 20 trials per task.

\subsection{Simulation Results and Policy Generality}
\label{sec:simulation_results}

\begin{table}[t]
    \centering
    \caption{\looseness=-2 \textbf{Simulation success rates (\%).} LIBERO-FT aggregates 150 rollouts across three policy seeds; Weight Sort uses 200 scenes with one seed. CIVI results are bold. Parentheses give changes from the corresponding RGB baseline in percentage points (pp); gains are shown in blue.}
    \label{tab:simulation}
    \footnotesize
    \setlength{\tabcolsep}{3pt}
    \renewcommand{\arraystretch}{1.08}
    \begin{tabular*}{\linewidth}{@{\extracolsep{\fill}}lccc@{}}
        \toprule
        Method & K4 & K10 & Weight Sort \\
        \midrule
        ImageNet DP-T & 43.33 & 93.33 & 7.00 \\
        \textbf{CIVI-DP, ImageNet} & \textbf{77.33}\cividelta{+34.00} & \textbf{94.00}\cividelta{+0.67} & \textbf{36.50}\cividelta{+29.50} \\
        \midrule
        DINO DP & 69.33 & 98.67 & 35.50 \\
        \textbf{CIVI-DP, DINO} & \textbf{87.33}\cividelta{+18.00} & \textbf{98.00}\cividrop{-0.67} & \textbf{45.00}\cividelta{+9.50} \\
        \midrule
        ImageNet DP-Force & 72.00 & 89.33 & 5.00 \\
        Contact-aware teacher & 82.67 & 97.33 & 73.50 \\
        \midrule
        $\pi_0$ & 68.00 & 94.67 & 44.50 \\
        \textbf{CIVI-}$\boldsymbol{\pi_0}$ & \textbf{79.33}\cividelta{+11.33} & \textbf{94.00}\cividrop{-0.67} & \textbf{79.00}\cividelta{+34.50} \\
        \bottomrule
    \end{tabular*}
\end{table}

Table~\ref{tab:simulation} shows a consistent pattern across ImageNet DP, DINO DP, and $\pi_0$. Six of the nine matched comparisons yield gains of 9.50--34.50 percentage points, covering all three policy variants on K4 and Weight Sort. The three K10 configurations achieve 94.00--98.00\% success with changes of at most 0.67 percentage points from their RGB baselines. Thus, the larger gains extend across both visual backbones and policy families, while their magnitude depends on the task and baseline performance.

\looseness=-1 This pattern supports the use of rendered RGB as a common interface for different policies. The two Weight Sort DP variants share the same frozen renderer despite using different visual backbones; CIVI-$\pi_0$ uses the same rendering formulation with its own action-learning objective. Together, these comparisons demonstrate that the learned image representation can support both Diffusion Policy and a vision--language--action model.

\begin{figure*}[t]
    \centering
    \includegraphics[width=\textwidth]{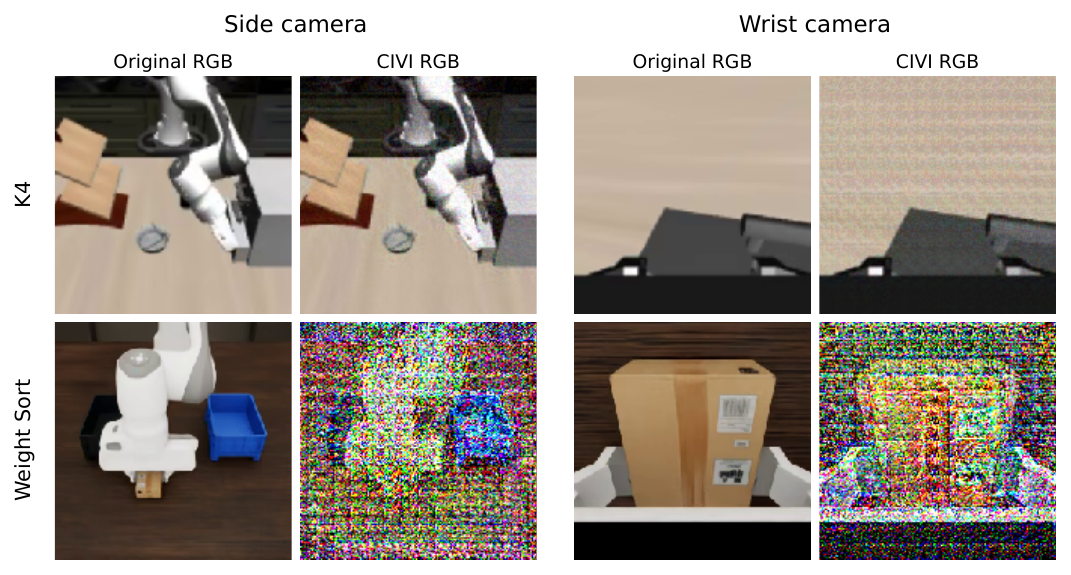}
    \caption{\looseness=-1 \textbf{Contact-informed rendering in simulation.} Each camera's original and CIVI panels show the same frame. The top row uses K4 demonstration episode 0, frame 110, with the constrained ImageNet-DP renderer; the bottom row uses Weight Sort scene 300, step 100, from a diagnostic CIVI-$\pi_0$ rollout. Both rows show contact; K4 panels are vertically flipped for display.}
    \label{fig:simulation_rendering}
\end{figure*}

\paragraph{Rendered observations.}
Figure~\ref{fig:simulation_rendering} illustrates the RGB interface used in these comparisons. Each original--CIVI pair holds the camera and time step fixed, exposing the image changes produced by rendering. The K4 pairs retain the scene appearance with small texture changes; Weight Sort shows pronounced color changes across both views, consistent with the full-image residual parameterization in Eq.~\ref{eq:residual_rendering}. These rendered observations enter the policies through their existing visual pathways, connecting the image-space formulation to the cross-policy comparisons in Table~\ref{tab:simulation}.

\subsection{Real-World Results}
\label{sec:real_world}

\begin{table}[t]
    \centering
    \caption{\textbf{Real-world success rates.} Successes out of 20 trials per task. Within each task, $\pi_0$ and DP share one frozen CIVI renderer. DP uses DDPM sampling. CIVI results are bold; blue values give gains over RGB in pp, computed before rounding.}
    \label{tab:real_world}
    \footnotesize
    \renewcommand{\arraystretch}{1.1}
    \setlength{\tabcolsep}{3pt}
    \begin{tabular*}{\linewidth}{@{\extracolsep{\fill}}lccccc@{}}
        \toprule
        & \multicolumn{2}{c}{$\pi_0$} & \multicolumn{2}{c}{DP} & \multirow{2}{*}{TA-VLA} \\
        \cmidrule(lr){2-3}\cmidrule(lr){4-5}
        Task & RGB & \textbf{CIVI} & RGB & \textbf{CIVI} & \\
        \midrule
        Wipe Board & 11/20 & \textbf{14/20}\cividelta{+15.0} & 4/20 & \textbf{10/20}\cividelta{+30.0} & 12/20 \\
        Peel Cucumber & 12/20 & \textbf{16/20}\cividelta{+20.0} & 6/20 & \textbf{9/20}\cividelta{+15.0} & 15/20 \\
        Open Switch & 8/20 & \textbf{13/20}\cividelta{+25.0} & 4/20 & \textbf{6/20}\cividelta{+10.0} & 11/20 \\
        \midrule
        Avg.\ (\%) & 51.7 & \textbf{71.7}\cividelta{+20.0} & 23.3 & \textbf{41.7}\cividelta{+18.3} & 63.3 \\
        \bottomrule
    \end{tabular*}
\end{table}

\looseness=-2 Table~\ref{tab:real_world} shows gains in all six task--policy pairs: 15--25 percentage points for $\pi_0$ and 10--30 for DP. Their average success rates rise from 51.7\% to 71.7\% and from 23.3\% to 41.7\%, respectively, corresponding to gains of 20.0 and 18.3 percentage points computed from the trial counts. CIVI-$\pi_0$ also exceeds TA-VLA's 63.3\% average success. The shared frozen renderer benefits both policy families across all three tasks while preserving their architectures and action-learning objectives throughout training.

The rollout sequences in Fig.~\ref{fig:contact_comparison} illustrate the task outcomes underlying these aggregate results. The final frames highlight switch actuation, remaining board markings, and the peeled region. Across the examples, the successful CIVI sequences show progress at the tool--object interface through the illustrated manipulation segment. These qualitative observations complement the repeated-trial success rates in Table~\ref{tab:real_world}.

\subsection{Wrench-Response Distillation Analysis}
\label{sec:ablation}

\begin{figure*}[t]
    \centering
    \includegraphics[width=\textwidth]{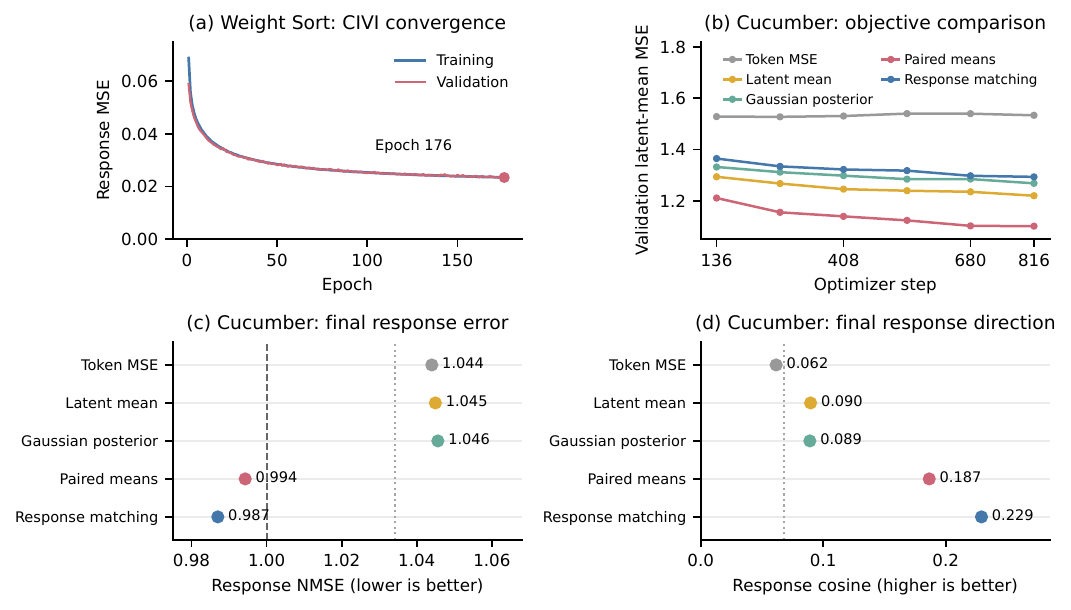}
    \caption{\textbf{Distillation convergence and objective comparison.} (a) Weight Sort training and validation response MSE; the marker identifies the selected checkpoint. (b) Common absolute latent-mean validation error for five objectives in a separate cucumber study. (c--d) Final response NMSE and direction cosine. The dashed line in (c) denotes zero response; dotted lines in (c--d) mark the common initialization. Weight Sort uses the full 256-dimensional context; the cucumber study uses a frozen 32-dimensional latent readout.}
    \label{fig:distillation_analysis}
\end{figure*}

\paragraph{Response alignment on Weight Sort.}
Figure~\ref{fig:distillation_analysis}(a) shows response learning in the full 256-dimensional context over 177 epochs. Training and validation errors decrease together, with a rapid initial reduction followed by gradual convergence. The selected checkpoint at epoch 176 reaches a validation MSE of 0.02345 and a training MSE of 0.02347. Setting the student response to zero gives a held-out MSE of 0.09286, so the learned renderer reduces this error by 74.7\%. The close training and validation curves show that response alignment extends to held-out windows.

\paragraph{Comparison of distillation objectives.}
Figures~\ref{fig:distillation_analysis}(b--d) compare five targets on cucumber demonstrations, labeled Token MSE, Latent mean, Gaussian posterior, Paired means, and Response matching. This offline study uses joint-torque histories and a frozen variational encoder mapping each 256-dimensional context token to a 32-dimensional posterior. Gaussian matching fits posterior means and standard deviations. Paired means fits the teacher's means under observed and alternative histories; Response matching fits their difference and the observed-history mean with equal weights.

All runs start from the same pretrained renderer and optimize its RGB branch for six epochs (816 steps), with identical sample order, batch size eight, and AdamW learning rate $5\times10^{-5}$. The teacher, latent encoder, and contact gates remain fixed. Training uses 1,088 contact windows from 37 episodes; evaluation uses 303 windows from three held-out episodes. We report final checkpoints from one training seed. Each evaluation window uses three contact-matched alternative histories from other held-out episodes, with images and contact gates fixed.

\paragraph{Absolute alignment and response transfer.}
Figure~\ref{fig:distillation_analysis}(b) tracks the same absolute latent-mean error for all objectives. Paired means reaches the lowest final MSE, 1.101. Panels (c--d) evaluate the feature changes induced by replacing the torque history. Response NMSE normalizes squared response error by the squared teacher-response norm, giving one for a zero student response; cosine measures the directional agreement of feature responses.

Both paired objectives move response NMSE below the dashed zero-response reference. Response matching achieves the lowest error, 0.987, and the highest cosine, 0.229; Paired means reaches 0.994 and 0.187. The other objectives yield NMSEs of 1.044--1.046 and cosines of 0.062--0.090. Relative to the common initial NMSE of 1.034, response error falls by 4.6\% with Response matching and 3.8\% with Paired means. Together, the error and direction metrics support paired response supervision for transferring the teacher's sensitivity to contact inputs into rendered images.

\section{Conclusion}
\label{sec:conclusion}

We presented CIVI, a contact-informed visuomotor interface that learns to encode contact measurements into RGB observations. Through teacher--student distillation, an action-supervised teacher provides feature responses to changes in the contact signal, which a student renderer learns to express through image modifications. Contact gating determines when rendering is activated. By matching paired responses together with an auxiliary absolute-context objective, CIVI transfers action-relevant interaction information into the visual observation space.

\looseness=-1 Within each task, the frozen renderer serves as a shared visual interface for downstream policies, which are trained or fine-tuned on the rendered observations using their original architectures and action-learning objectives. Across three real-world contact-rich tasks, CIVI improves average success by 20.0 percentage points for $\pi_0$ and 18.3 percentage points for Diffusion Policy. These results demonstrate that the same learned torque-to-image mapping can benefit both policy families within a task. The objective study shows that explicit response matching improves contact-response alignment among the explored targets, while the Weight Sort training curves demonstrate response learning throughout the full context space.

\looseness=-2 These findings support learned image-space rendering as a practical interface for reusing interaction information across policy architectures. By separating torque integration from downstream policy design, CIVI delivers contact information through the existing visual inputs of each downstream policy. Future work will investigate whether the learned interface can generalize across tasks and robots, and how its effectiveness depends on the accuracy of torque estimation and online contact-phase prediction at deployment.

\section*{LLM Usage Statement}
We used LLM to assist in refining author-written text, code, experimental analyses, visual materials, and the presentation of author-developed ideas and conclusions. No AI tools were used for related work, citations, or dataset creation and annotation. The manuscript was not submitted to an LLM for reviewer-style feedback. The authors take full responsibility for all submitted content.

\clearpage
{
    \small
    \setlength{\bibsep}{2pt}
    \bibliographystyle{unsrtnat}
    \bibliography{main}
}

\end{document}